\documentclass{article}

\usepackage{microtype}
\usepackage{graphicx}
\usepackage{subcaption}
\usepackage{caption}
\usepackage{booktabs} 
\usepackage{multirow}
\usepackage[ruled,vlined]{algorithm2e}
\usepackage{cite}

\usepackage{hyperref}

\usepackage[preprint]{icml2026}

\usepackage{amsmath}
\usepackage{amssymb}
\usepackage{mathtools}
\usepackage{amsthm}

\usepackage[capitalize,noabbrev]{cleveref}

\theoremstyle{plain}

\theoremstyle{definition}

\theoremstyle{remark}

\usepackage[textsize=tiny]{todonotes}

\begin{document}

\twocolumn[
  \icmltitle{PhysConSR: Learning Fast Differentiable Physically-Informed Continuous Medical Super-Resolution via 2D Gaussians}



  \ificmlshowauthors
    \newcounter{@affilnudt}\setcounter{@affilnudt}{1}
    \newcounter{@affilant}\setcounter{@affilant}{2}
    \newcounter{@affilcas}\setcounter{@affilcas}{3}
    \newcounter{@affilustc}\setcounter{@affilustc}{4}
    \newcounter{@affilpumch}\setcounter{@affilpumch}{5}
    \setcounter{@affiliationcounter}{5}
  \fi

  \begin{icmlauthorlist}
    \icmlauthor{Zhifeng Wang}{nudt,ant}
    \icmlauthor{Long Peng}{ustc}
    \icmlauthor{Xingyue Zhao}{pumch}
    \icmlauthor{Chenyang Zhu}{nudt}
    \icmlauthor{Kai Xu}{cas}
    \icmlauthor{Renjiao Yi}{nudt}
  \end{icmlauthorlist}

  \icmlaffiliation{nudt}{National University of Defense Technology}
  \icmlaffiliation{ant}{Ant Group}
  \icmlaffiliation{cas}{Institute of AI for Industries, Chinese Academy of Sciences}
  \icmlaffiliation{ustc}{University of Science and Technology of China}
  \icmlaffiliation{pumch}{Peking Union Medical College Hospital, Peking Union Medical College}

  \ificmlshowauthors
    \expandafter\gdef\csname icmlcorrespondingauthor@text\endcsname{Renjiao Yi}
  \else
    \icmlcorrespondingauthor{Renjiao Yi}{}
  \fi

  \icmlkeywords{Machine Learning, ICML}

  \vskip 0.2in
   
  \noindent\parbox{\textwidth}{%
  \centering
  \protect\includegraphics[width=\textwidth]{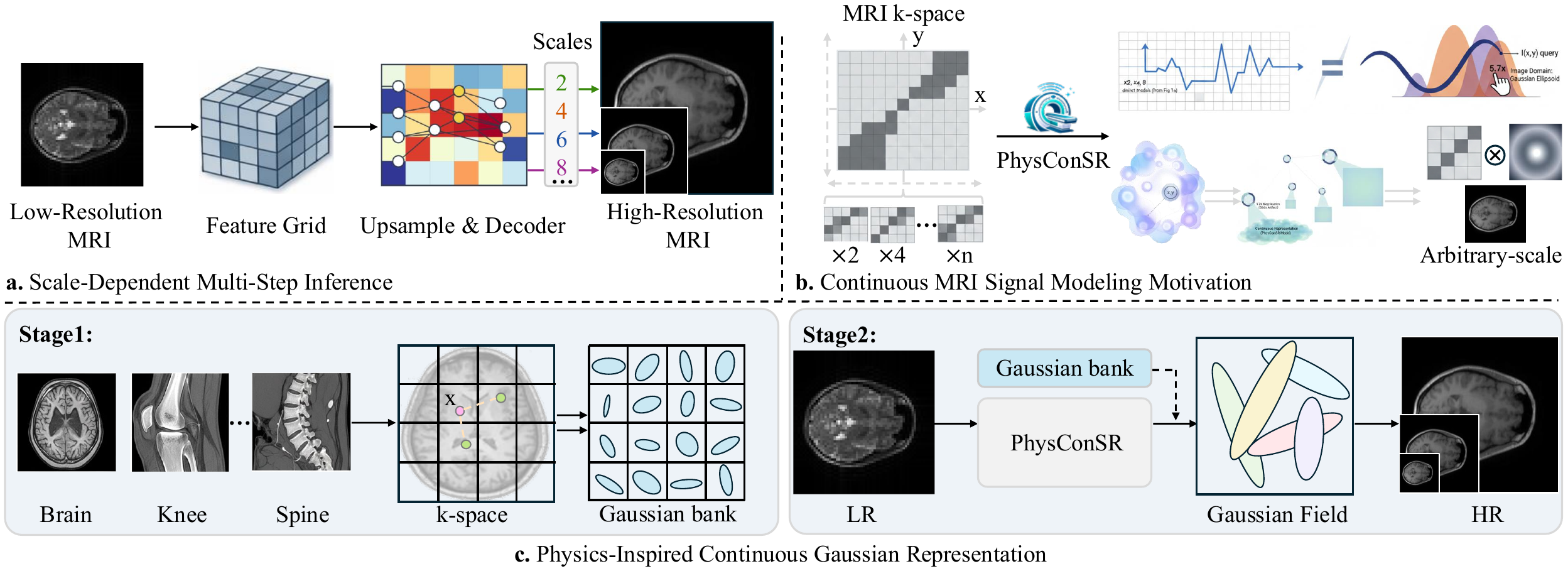}\par
  \vspace{-0.2cm}
  \protect\captionof{figure}{(a) Existing INRs methods require multi-step, scale-dependent decoding, leading to repeated inference. (b–c) Our method learns a continuous high-resolution representation enabling efficient arbitrary-scale rendering from low-resolution inputs.}%
  \protect\label{fig:teaser}}
\vskip 0.2in

]



\printAffiliationsAndNotice{}  

\begin{abstract}
Magnetic resonance imaging (MRI) is crucial for clinical diagnosis. However, scan time and hardware constraints often result in low-resolution or anisotropic acquisitions, limiting the detection of fine anatomical structures and subtle lesions. Existing super-resolution methods are designed for fixed magnification factors, thereby limiting their ability to support arbitrary-scale image reconstruction. Implicit neural representations partially relax this constraint but often require high inference costs and lack explicit physical priors.
We propose \textbf{PhysConSR}, a physics-inspired medical image super-resolution framework that directly generates high-resolution MRI images at arbitrary scales without retraining 2D Gaussian representations. A physics-guided Gaussian covariance bank models anisotropic MRI priors informed by k-space statistics. Adaptive continuous Gaussian refinement with covariance weighting and signal-driven spatial adjustment enables flexible and accurate arbitrary-scale reconstruction. Extensive experiments across diverse anatomical MRI datasets demonstrate high-quality and efficient arbitrary-scale MRI super-resolution, outperforming state-of-the-art methods.
\end{abstract}

\section{Introduction}
Magnetic Resonance Imaging (MRI) is a widely used medical imaging modality for visualising anatomical structures. In clinical settings, MRI acquisition is fundamentally constrained by scan time, signal-to-noise ratio, patient motion, and hardware limitations. These constraints often require sparse or anisotropic sampling, which limits spatial resolution and degrades the representation of fine anatomical details and lesion boundaries. MRI super-resolution (MRI-SR) aims to overcome this limitation by reconstructing high-resolution images from low-resolution MRI data without increasing acquisition cost, thereby improving image quality and clinical applicability.

As shown in Fig.~\ref{fig:teaser} (a), most existing MRI super-resolution methods are designed for fixed upsampling factors and require separate models for different scales, which limits flexibility and increases computational cost. In contrast, arbitrary-scale MRI super-resolution achieves reconstruction across a continuous range of magnifications using a single model, offering a more scalable and efficient solution that has attracted attention.

Among these approaches, Implicit neural representations (INRs) have emerged as a representative paradigm and have demonstrated notable visual improvements. INRs learns a continuous mapping from spatial coordinates to image intensities and typically regresses the pixel values on a feature grid by Multi-Level Processing. DINet~\cite{wei2025multi} employs a dynamic implicit network to enable arbitrary-scale MRI super-resolution through coordinate-based decoding.
CycleINR~\cite{fang2024cycleinr} combines INRs with cycle-consistent learning to model bidirectional mappings between degradation and super-resolution in continuous coordinate space. 


However, this type of method still has limitations in reconstruction quality and efficiency. On the one hand, due to the inherent constraints of the implicit function, it is difficult to effectively characterise the physical processes underlying complex continuous magnetisation signals in MRI, thereby limiting reconstruction accuracy. On the other hand, this type of method relies on repeatedly performing upsampling and decoding processes at different scales, resulting in high inference costs and making it more difficult to meet the needs of practical clinical applications.

Low-resolution MRI arises from inherent limitations in k-space coverage and sampling completeness. These limitations suppress high-frequency spectral components during acquisition and degrade fine structural details. 
Based on this observation, we reconsider MRI super-resolution from a continuous signal-modelling perspective rather than conventional discrete upscaling strategies. Since MRI measurements arise from band-limited k-space sampling, the image signal is inherently continuous in the spatial domain. As illustrated in Fig.~\ref{fig:teaser} (b), modelling MRI in a continuous manner enables arbitrary-scale reconstruction via continuous sampling, while avoiding redundant multi-stage upsampling and scale-specific decoding. This formulation yields more consistent representations across resolutions and better reflects the physical characteristics of MRI acquisition.

Motivated by this insight, we propose \textbf{PhysConSR}, a physics-inspired framework for arbitrary-scale MRI super-resolution. PhysConSR employs a physics-aware continuous Gaussian representation with multi-anatomy priors to directly model high-resolution MRI signals, enabling efficient reconstruction from low-resolution inputs across arbitrary scales.
The framework follows a two-stage design, as illustrated in Fig.~\ref{fig:teaser} (c). \textbf{In the first stage}, it adopts a pixel-to-Gaussian paradigm and pretrains on large-scale MRI data from multiple anatomical regions to learn anatomy-specific structural priors. \textbf{In the second stage}, the model directly samples and renders in continuous representation space, enabling high-resolution MRI reconstruction at arbitrary scales without progressive upsampling. To demonstrate effectiveness, we evaluate on multiple public datasets and a private real-world dataset. The results demonstrate that PhysConSR achieves high-quality reconstruction across various anatomies. The code will be released publicly upon acceptance. The contributions are summarised as follows:
\begin{itemize}
    \item \textbf{PhysConSR} is presented as a physics-inspired continuous super-resolution framework that reconstructs high-resolution MRI signals directly from low-resolution inputs, enabling arbitrary-scale MRI super-resolution without discrete upsampling.
    \item A physics-aware continuous Gaussian representation with multi-anatomy priors is developed through a pixel-to-Gaussian paradigm across diverse anatomical regions, which preserves fine anatomical structures and improves reconstruction consistency.
    \item Extensive experiments on multiple public benchmarks and a private real-world dataset show that PhysConSR achieves high-quality arbitrary-scale MRI reconstruction across diverse anatomical scenarios.
\end{itemize}
\begin{figure*}[t]
  \vspace{-0.6mm}
  \begin{center}
    \centerline{\includegraphics[width=\textwidth]{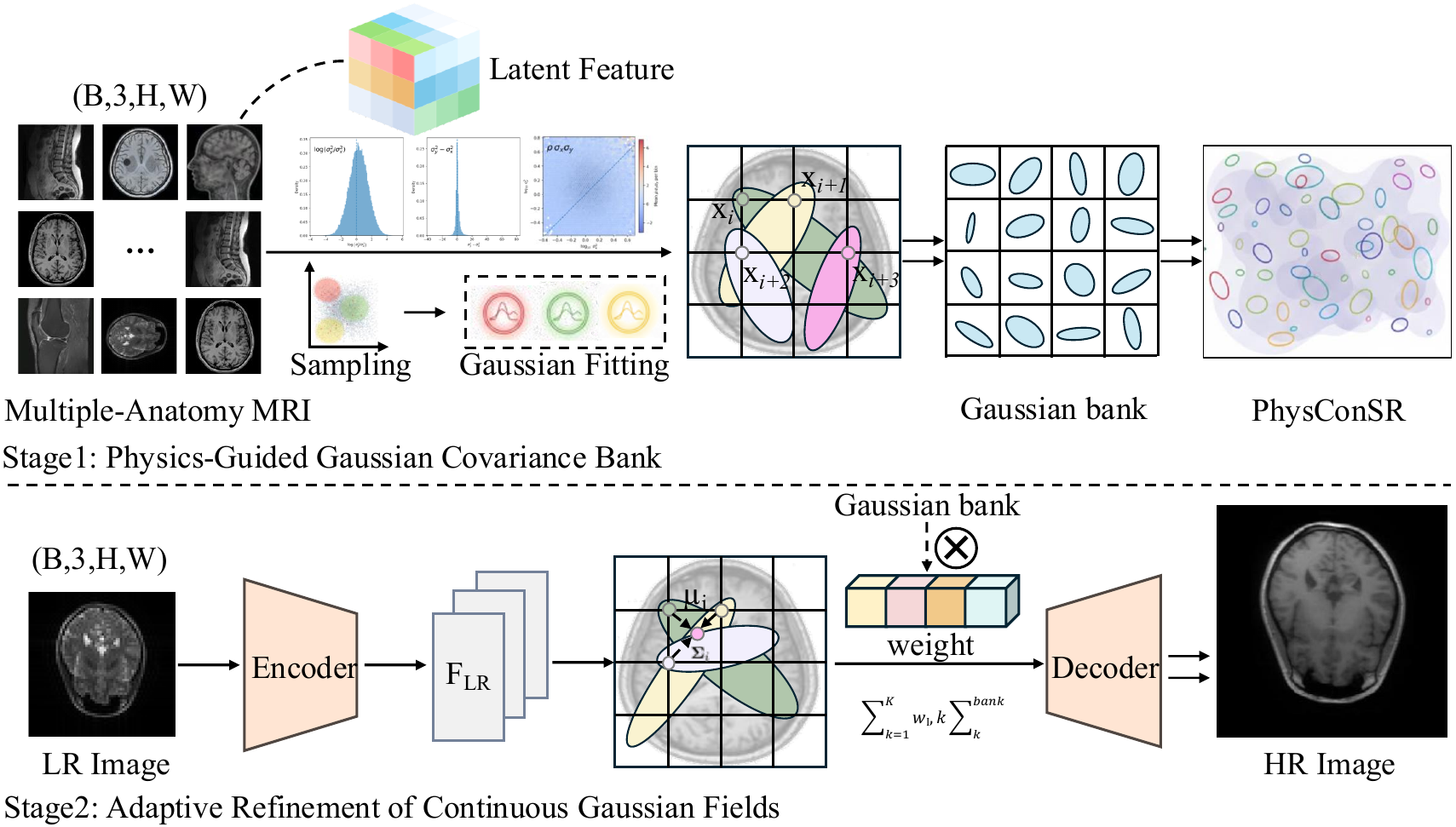}}
    \caption{\textbf{The overall framework of PhysConSR.} The framework learns a continuous Gaussian-based representation for MRI super-resolution, in which an anatomy-guided Gaussian parametrization provides structured covariance initialization, followed by adaptive refinement driven by low-resolution inputs.}
\label{fig:framework_overview}
  \end{center}
  \vspace{-0.6cm}
\end{figure*}
\section{Related Works}
\subsection{Medical Image Super-Resolution}
Medical image super-resolution (MISR) aims to recover high-resolution anatomical details degraded by limited acquisition time, hardware constraints, and dose considerations. Early MISR methods rely on fixed-scale cnn or transformer models~\cite{qiu2023medical,puttagunta2022swinir,qin2025cnn,cheng2024medical,wei2025multi}, whose scale-specific training limits flexibility in clinical workflows and often requires separate models for different magnification factors.
To enable arbitrary-scale reconstruction, recent works adopt implicit neural representations that model images as continuous coordinate-to-intensity functions~\cite{ekanayake2025seco,fang2024cycleinr,zhang2025nexus}. While these methods provide scale flexibility, they incur high computational cost due to dense coordinate querying and suffer from spectral bias, leading to over-smoothed anatomical structures at large magnifications.
In parallel, multi-contrast MISR exploits complementary MRI contrasts via cross-contrast fusion or attention mechanisms~\cite{lyu2020multi,wang2025multi,huang2023accurate,feng2024exploring,wang2025vastsd,wang2025angio}, improving reconstruction by leveraging signal information. However, contrast heterogeneity and spatial misalignment across modalities remain challenging. These limitations motivate the development of efficient, continuous, and structure-preserving MISR frameworks.

\subsection{Implicit Continuous Representations for Super-Resolution}
Implicit neural representations (INRs)~\cite{sitzmann2020implicit,molaei2023implicit,xu2023nesvor} have become a representative paradigm for arbitrary-scale super-resolution (SR), learning continuous coordinate-to-intensity functions conditioned on low-resolution features. This formulation enables scale-free magnification and has been extensively studied through coordinate-based decoders with local feature grids, scale-aware conditioning, and enhanced positional encoding~\cite{aiyetigbo2025implicit,hu2019meta,park2021nerfies,zhang2022implicit,ignatov2025rgb}. These designs improve flexibility across scales and partially enhance local detail modeling.
Recent works further extend INRs to medical SR to handle anisotropic resolution and diverse acquisition protocols, such as CycleINR~\cite{fang2024cycleinr} and DP-INR~\cite{lyu2025diffusion}. Despite these advances, INR-based methods remain limited by intrinsic spectral bias, which often leads to over-smoothing of high-frequency anatomical structures, especially under large magnification factors. Moreover, dense coordinate querying requires repeated function evaluations for each output location, resulting in substantial inference-time overhead. Since neighbouring coordinates are processed independently, redundant computation is introduced, which severely limits scalability to high-resolution outputs and real-time clinical deployment.

\subsection{Gaussian Splatting}
Gaussian Splatting~\cite{fei20243d,marzol2025medgs,guo2024free,gao2024partgs} is an explicit scene representation originally proposed by Kerbl et al.~\cite{kerbl20233d} for real-time radiance field rendering. It models scenes using a collection of optimizable Gaussian primitives with explicit spatial and appearance parameters. Compared to NeRF-based~\cite{mildenhall2021nerf,corona2022mednerf,chen2023cunerf,wen2025cad} implicit MLP representations, this explicit formulation enables faster rendering, more stable optimisation, and better preservation of high-frequency details. Motivated by 3D reconstruction~\cite{wang2024cardiovascular}, Gaussian Splatting has been extended to 2D for explicit continuous image representation.

For example, GaussianImage~\cite{zhang2024gaussianimage} enables fast rendering through deep fitting and rendering pipeline optimisation. GaussianSR~\cite{hu2025gaussiansr} pioneers the use of 2DGS for image super-resolution by modelling each pixel as a continuous Gaussian field. ContinuousSR~\cite{peng2025pixel} demonstrates that such 2DGS-based representations can alleviate the over-smoothing issue inherent to INR-based methods on natural images. Nevertheless, existing approaches are still confined to natural image domains and remain limited in their ability to reconstruct truly continuous high-resolution signals.

\section{Method}
Fig.~\ref{fig:framework_overview} overviews PhysConSR, which formulates MRI super-resolution as learning a continuous signal representation rather than discrete pixel-wise upsampling.
Sec.~\ref{sec:gaussian_bank} introduces a physics-guided Gaussian covariance bank that constrains covariance learning to a compact space consistent with bounded and anisotropic k-space sampling.
Building on this prior, Sec.~\ref{sec:adapt} adaptively refines covariance mixtures and Gaussian centers using local low-resolution features to capture anatomical variability and sub-pixel spatial deviations.
Sec.~\ref{sec:arch_loss} presents the encoder--decoder architecture and training objective, mapping low-resolution features to Gaussian parameters under spatial and frequency-domain supervision.
The resulting continuous Gaussian field is explicitly aggregated for arbitrary-scale MRI super-resolution.

\subsection{Physics-Guided Gaussian Covariance Bank}\label{sec:gaussian_bank}
\paragraph{MRI imaging physics and k-space constraints.}
MRI acquires signals in the spatial-frequency domain (k-space), where the measured data correspond to partial Fourier samples of an underlying continuous image. Let $x(\mathbf{r})$ denote the underlying continuous MRI defined over spatial coordinate $\mathbf{r}\in\mathbb{R}^2$. The acquisition process can be described as:
\begin{equation}
y(\mathbf{k}) = \mathcal{P}(\mathbf{k})\,\mathcal{F}\{x\}(\mathbf{k}) + \epsilon(\mathbf{k}),
\end{equation}
where $\mathcal{F}$ denotes the Fourier transform, $\mathcal{P}$ the sampling operator determined by the k-space trajectory, and $\epsilon$ is noise. In practice, k-space sampling is finite and often anisotropic due to hardware and acquisition constraints, resulting in inherently band-limited images with direction-dependent spatial correlations.
These acquisition characteristics motivate modelling structured and anisotropic spatial covariance patterns in MRI images.

\paragraph{Gaussian covariance bank for MRI-consistent representation learning.}
We model the MRI images explicitly as finite superposition of Gaussian primitives:
\begin{equation}
x(\mathbf{r}) = \sum_{i=1}^{N} a_i\,
\exp\!\Big(-\tfrac{1}{2}(\mathbf{r}-\boldsymbol{\mu}_i)^\top
\boldsymbol{\Sigma}_i^{-1}(\mathbf{r}-\boldsymbol{\mu}_i)\Big),
\end{equation}
where $a_i \in \mathbb{R}$ denotes the Gaussian amplitude, $\boldsymbol{\mu}_i$ the spatial center, and $\boldsymbol{\Sigma}_i \succ 0$ the covariance matrix that encodes spatial extent and orientation. Each covariance matrix is parameterized by its Cholesky factor $\boldsymbol{\Sigma}_i=\mathbf{L}_i\mathbf{L}_i^\top$, ensuring positive definiteness. Owing to the closure property of Gaussian functions under the Fourier transform, this representation admits a closed-form realization in k-space.
\begin{equation}
\mathcal{F}\{x\}(\mathbf{k})
= \sum_{i=1}^{N} \tilde{a}_i\,
e^{-j2\pi \mathbf{k}^\top \boldsymbol{\mu}_i}
\exp\!\big(-2\pi^2 \mathbf{k}^\top \boldsymbol{\Sigma}_i \mathbf{k}\big),
\end{equation}
which indicates that each image-space Gaussian induces an anisotropic Gaussian envelope in k-space, governing the frequency attenuation profile. Owing to the bounded k-space support in MRI acquisition, a finite mixture of such primitives suffices to approximate the acquired spectrum, implying that the covariance matrices $\boldsymbol{\Sigma}_i$ are not arbitrary but lie in an implicitly constrained and structured subset induced by MRI acquisition physics, despite the absence of a closed-form analytical characterisation.

To approximate this implicitly defined, physics-induced feasible covariance set, we perform statistical analysis on high-resolution MRI data spanning multiple anatomical regions, including brain, spine, and knee, using both public benchmarks and large-scale internal datasets. Specifically, we fit 2D Gaussian fields to high-resolution MRI slices and collect covariance parameters in Cholesky form. Aggregating these statistics across datasets reveals that the resulting covariance distributions are highly structured and confined to a limited region of the parameter space, consistent with the band-limited and anisotropic characteristics of MRI acquisition.

Based on these observations, we construct an \emph{MRI Gaussian Covariance Bank} by discretizing the empirically supported covariance space, defined as:
\begin{equation}
\mathcal{B}=\{\mathbf{L}^{(k)}\}_{k=1}^{K},
\end{equation}
which is obtained by aggregating the Cholesky factors from optimization-based Gaussian fitting. During learning, instead of unconstrained covariance regression, we express each covariance as a convex combination of bank elements.
\begin{equation}
\boldsymbol{\Sigma}_i
= \sum_{k=1}^{K}\alpha_{i,k}\,\mathbf{L}^{(k)}\mathbf{L}^{(k)\top},
\quad \alpha_{i,k}\ge0,\ \sum_k\alpha_{i,k}=1.
\end{equation}
This formulation embeds MRI-specific acquisition priors by casting covariance learning as coefficient prediction over a physics-consistent basis, enforcing a persistent structural constraint during training and inference. As a result, it regularises model capacity, prevents implausible covariance configurations, and improves numerical stability and interpretability.
Despite the finite bank size, the joint space of Gaussian amplitudes, locations, and mixture weights remains expressive to model anatomical variability. Gaussian bank algorithm is provided in the supplementary materials.

\subsection{Adaptive Continuous Gaussian Refinement}\label{sec:adapt}
\begin{figure}
  \centering
  \includegraphics[width=\linewidth]{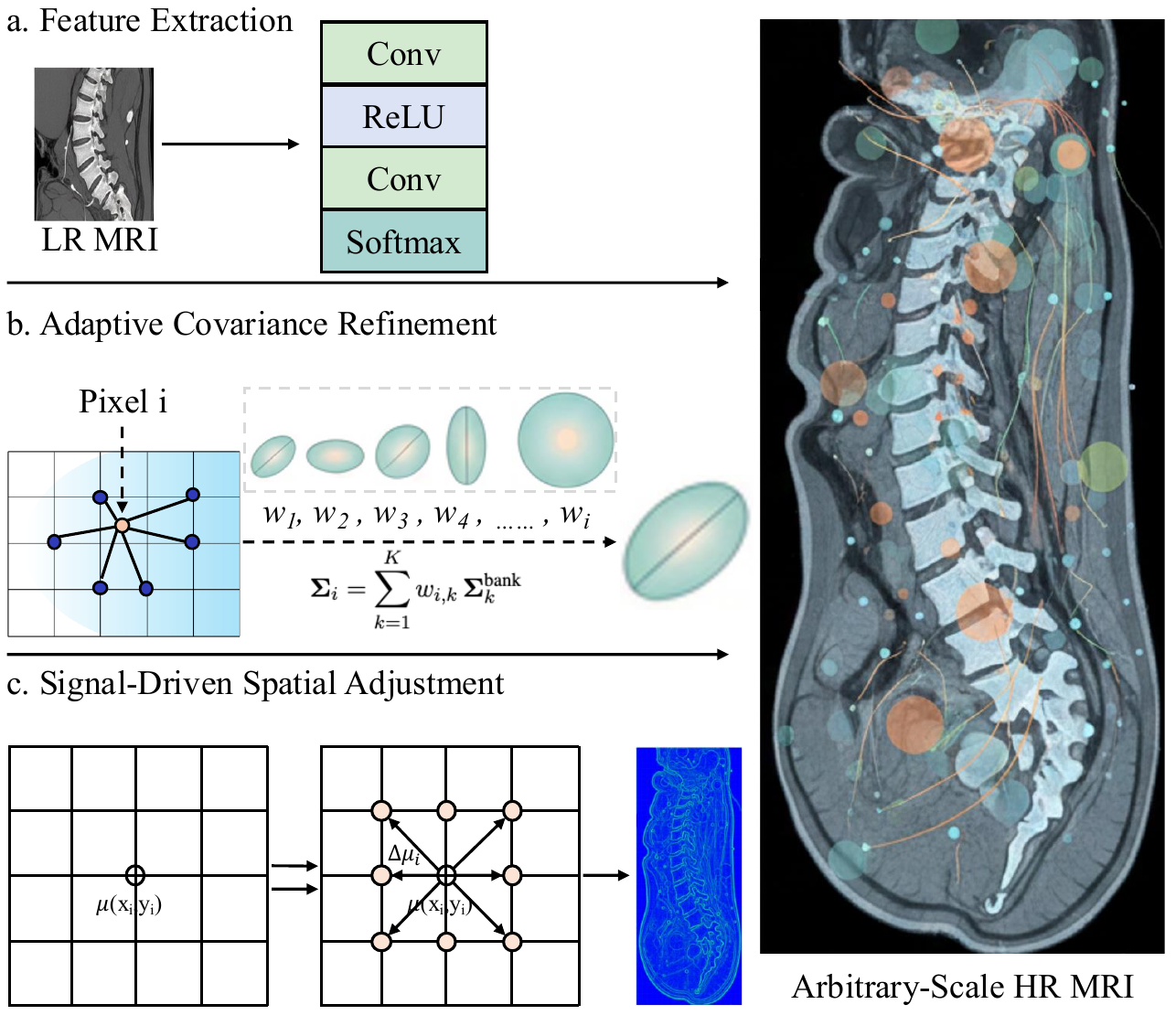} 
  \caption{Adaptive refinement of continuous Gaussian representations for structure-aware MRI reconstruction.}
  \label{fig:adapt}
  \vspace{-0.3cm}
\end{figure}

Building on the structured initialisation provided by the Gaussian covariance bank, high-quality MRI reconstruction further requires adaptive refinement to capture local signal anisotropy and sub-voxel spatial variations. In particular, MRI signals exhibit direction-dependent spatial support and continuous magnetisation distributions that are not strictly aligned with discrete pixel grids. We therefore refine both the covariance and spatial location of Gaussian kernels based on local image features. An overview of the proposed adaptive refinement strategy is illustrated in Fig.~\ref{fig:adapt}.
\paragraph{Adaptive Covariance Refinement.}
Each Gaussian kernel is associated with a covariance matrix that characterises the local spatial extent, anisotropy, and orientation of the underlying MRI signal.
\begin{equation}
\boldsymbol{\Sigma}_i =
\begin{bmatrix}
\sigma_{i,x}^2 & \rho_i \sigma_{i,x}\sigma_{i,y} \\
\rho_i \sigma_{i,x}\sigma_{i,y} & \sigma_{i,y}^2
\end{bmatrix},
\end{equation}
where $\sigma_{i,x}$ and $\sigma_{i,y}$ control the principal spatial scales and
$\rho_i$ encodes orientation. Directly regressing such parameters is challenging
due to positive definiteness constraints and sensitivity to perturbations.
Instead, as illustrated in Fig.~\ref{fig:adapt} (b), we express each covariance as a
convex combination of pre-defined bases from the covariance bank:
\begin{equation}
\boldsymbol{\Sigma}_i = \sum_{k=1}^{K} w_{i,k} \, \boldsymbol{\Sigma}_k^{\text{bank}},
\quad \sum_k w_{i,k} = 1,
\end{equation}
where $\{\boldsymbol{\Sigma}_k^{\text{bank}}\}$ denotes the covariance bank obtained
in the first stage. The adaptive weights are predicted from local low-resolution
features as:
\begin{equation}
\mathbf{w}_i = \mathrm{Softmax}\big( f_{\text{cov}}(\mathbf{F}_{\text{LR}}(i)) \big),
\end{equation}
which enforces non-negativity and stable normalization. This design enables spatially adaptive covariance estimation while preserving numerical stability and alignment with the physics-guided covariance basis.

\paragraph{Signal-Driven Spatial Adjustment.}
Due to partial volume effects and anisotropic MRI sampling, the effective centers of continuous image structures may not align perfectly with discrete pixel locations. To account for this discrepancy, we initialize Gaussian centers at pixel coordinates and introduce a signal-driven spatial refinement term:
\begin{equation}
\boldsymbol{\mu}_i^{(0)} = (x_i, y_i),
\end{equation}
\begin{equation}
\Delta \boldsymbol{\mu}_i = \tanh\!\left( f_{\text{pos}}(\mathbf{F}_{\text{LR}}(i)) \right),
\end{equation}
\begin{equation}
\boldsymbol{\mu}_i = \boldsymbol{\mu}_i^{(0)} + \Delta \boldsymbol{\mu}_i,
\end{equation}
which defines a bounded sub-pixel offset predicted by $f_{\text{pos}}(\cdot)$, a lightweight feature-to-offset prediction network that maps local low-resolution features $\mathbf{F}_{\text{LR}}(i)$ to spatial displacement vectors. The use of the $\tanh$ activation ensures that the predicted offsets remain within a limited spatial range, promoting stable optimisation. As illustrated in Fig.~\ref{fig:adapt} (c), this adaptive center refinement allows the continuous Gaussian representation to deviate from rigid pixel grids and better align with local anatomical structures, leading to improved representation of fine structural boundaries.

\paragraph{Continuous Signal Reconstruction.}
The refined continuous representation is evaluated by superposition:
\begin{equation}
\hat{f}(x,y) = \sum_{i=1}^{N} G_i(x,y \mid \boldsymbol{\mu}_i, \boldsymbol{\Sigma}_i, a_i),
\end{equation}
where $G_i(\cdot)$ denotes the $i$-th 2D Gaussian primitive parameterized by its center, covariance, and amplitude. This explicit continuous formulation enables efficient arbitrary-scale reconstruction through direct sampling of the Gaussian field, without relying on discrete upsampling operations.

\subsection{Network Architecture and Loss}\label{sec:arch_loss}
\paragraph{Network Architecture.}
PhysConSR adopts an encoder--decoder architecture to parameterize a continuous Gaussian representation from low-resolution inputs.
Given $I_{\mathrm{LR}}$, a SwinIR-based encoder extracts a feature map $F = E(I_{\mathrm{LR}})$, which is further processed by PixelUnshuffle to enhance local context aggregation.
A cross-attention Transformer decoder then maps continuous spatial queries $\mathbf{q} \in \mathbb{R}^2$ and encoder features $F$ to a compact parameter vector
\begin{equation}
\mathbf{o}(\mathbf{q}) = D(\mathbf{q}, F), \quad \mathbf{o} \in \mathbb{R}^5,
\end{equation}
encoding color responses and sub-pixel offsets for Gaussian primitives.
Instead of directly regressing pixel intensities, PhysConSR employs an explicit Gaussian aggregation operator to render images at arbitrary resolutions, enabling efficient scale-agnostic reconstruction.

\paragraph{Loss Functions.}
During the second training stage, we employ an $\ell_1$ reconstruction loss with frequency-domain regularization, where the objective is $\mathcal{L} = \mathcal{L}_{\mathrm{img}} + \lambda \, \mathcal{L}_{\mathrm{freq}}$.

Image-domain supervision is provided by an $\ell_1$ loss,
$\mathcal{L}_{\mathrm{img}}=\|\hat{I}_{\mathrm{HR}} - I_{\mathrm{HR}}\|_1$,
augmented with a frequency-domain term
$\mathcal{L}_{\mathrm{freq}}=\left\|\mathcal{F}(\hat{I}_{\mathrm{HR}})-\mathcal{F}(I_{\mathrm{HR}})\right\|_1$,
where $\mathcal{F}(\cdot)$ denotes the real-valued 2D Fourier transform and $\lambda = 0.05$.

\section{Experiments}
\begin{table*}[t]
\centering
\renewcommand{\arraystretch}{1.15}
\resizebox{\textwidth}{!}{%
\begin{tabular}{c|c|cc|cc|cc|cc|cc|cc|cc}
\hline
\multirow{2}{*}{Datasets} & \multirow{2}{*}{Methods} &
\multicolumn{2}{c|}{$\times$2} &
\multicolumn{2}{c|}{$\times$4} &
\multicolumn{2}{c|}{$\times$6} &
\multicolumn{2}{c|}{$\times$8} &
\multicolumn{2}{c|}{$\times$10} &
\multicolumn{2}{c|}{$\times$12} &
\multicolumn{2}{c}{$\times$16} \\
& & PSNR $\uparrow$ & SSIM $\uparrow$
& PSNR $\uparrow$ & SSIM $\uparrow$
& PSNR $\uparrow$ & SSIM $\uparrow$
& PSNR $\uparrow$ & SSIM $\uparrow$
& PSNR $\uparrow$ & SSIM $\uparrow$
& PSNR $\uparrow$ & SSIM $\uparrow$
& PSNR $\uparrow$ & SSIM $\uparrow$ \\ \hline

\multirow{6}{*}{IXI}
& Cubic      & 31.23 & 0.921 & 26.42 & 0.812 & 24.16 & 0.745 & 22.16 & 0.685 & 20.85 & 0.621 & 19.46 & 0.563 & 18.48 & 0.512 \\
& TVSRN      & 33.45 & 0.943 & 27.75 & 0.848 & 25.08 & 0.773 & 24.26 & 0.751 & 22.86 & 0.695 & 21.94 & 0.658 & 21.34 & 0.624 \\
& GaussianSR & 36.46 & 0.958 & 31.48 & 0.914 & 28.65 & 0.865 & 27.52 & 0.834 & 26.14 & 0.795 & 24.86 & 0.752 & 23.18 & 0.705 \\
& MambaSR    & 38.32 & 0.966 & 33.54 & 0.937 & 31.14 & 0.902 & 29.86 & 0.884 & 28.43 & 0.849 & 27.13 & 0.818 & 25.60 & 0.792 \\
& DINet      & \underline{38.47} & \underline{0.968}
              & \underline{34.52} & \underline{0.941}
              & \underline{31.43} & \underline{0.908}
              & \underline{30.32} & \underline{0.895}
              & \underline{29.62} & \underline{0.854}
              & \underline{28.52} & \underline{0.827}
              & \underline{26.73} & \underline{0.806} \\
\cline{2-16}
& Ours       & \textbf{39.84} & \textbf{0.972}
              & \textbf{35.12} & \textbf{0.945}
              & \textbf{32.86} & \textbf{0.914}
              & \textbf{31.44} & \textbf{0.913}
              & \textbf{30.12} & \textbf{0.868}
              & \textbf{28.87} & \textbf{0.835}
              & \textbf{27.43} & \textbf{0.812} \\ \hline

\multirow{6}{*}{BraTS}
& Cubic      & 32.16 & 0.962 & 28.50 & 0.912 & 26.35 & 0.865 & 24.61 & 0.824 & 23.18 & 0.785 & 22.05 & 0.756 & 20.45 & 0.731 \\
& TVSRN      & 34.33 & 0.984 & 32.45 & 0.951 & 29.08 & 0.912 & 28.50 & 0.902 & 27.12 & 0.868 & 25.83 & 0.835 & 24.34 & 0.814 \\
& GaussianSR & 38.04 & 0.987 & 32.48 & 0.951 & 30.53 & 0.928 & 29.13 & 0.914 & 27.85 & 0.892 & 26.63 & 0.871 & 25.40 & 0.852 \\
& MambaSR    & 40.03 & 0.988 & 35.86 & 0.972 & 33.46 & 0.955 & 31.82 & 0.941 & 30.63 & 0.925 & 29.50 & 0.913 & 28.13 & 0.899 \\
& DINet      & \underline{40.62} & \underline{0.989}
              & \underline{36.82} & \underline{0.973}
              & \underline{34.78} & \underline{0.961}
              & \underline{32.43} & \underline{0.949}
              & \underline{31.82} & \underline{0.928}
              & \underline{30.04} & \underline{0.919}
              & \underline{28.92} & \underline{0.903} \\
\cline{2-16}
& Ours       & \textbf{41.63} & \textbf{0.991}
              & \textbf{37.52} & \textbf{0.979}
              & \textbf{35.24} & \textbf{0.966}
              & \textbf{33.58} & \textbf{0.955}
              & \textbf{32.36} & \textbf{0.938}
              & \textbf{31.26} & \textbf{0.929}
              & \textbf{29.94} & \textbf{0.914} \\ \hline

\multirow{6}{*}{\begin{tabular}[c]{@{}c@{}}Pituitary\\(in-house)\end{tabular}}
& Cubic      & 33.45 & 0.968 & 29.96 & 0.925 & 27.60 & 0.885 & 25.95 & 0.842 & 24.38 & 0.801 & 23.14 & 0.768 & 21.53 & 0.742 \\
& TVSRN      & 35.62 & 0.986 & 33.80 & 0.958 & 30.25 & 0.924 & 29.68 & 0.916 & 28.45 & 0.882 & 27.10 & 0.851 & 25.62 & 0.828 \\
& GaussianSR & 39.50 & 0.990 & 33.95 & 0.961 & 32.26 & 0.938 & 30.67 & 0.925 & 29.40 & 0.903 & 28.16 & 0.882 & 26.90 & 0.864 \\
& MambaSR    & 41.95 & 0.994 & 37.17 & 0.978 & 35.13 & 0.964 & 33.67 & 0.952 & 32.52 & 0.938 & 31.37 & 0.926 & 30.06 & 0.911 \\
& DINet      & \underline{42.63} & \underline{0.995}
              & \underline{37.96} & \underline{0.981}
              & \underline{36.12} & \underline{0.969}
              & \underline{34.73} & \underline{0.958}
              & \underline{33.61} & \underline{0.945}
              & \underline{32.73} & \underline{0.934}
              & \underline{31.45} & \underline{0.923} \\
\cline{2-16}
& Ours       & \textbf{43.53} & \textbf{0.996}
              & \textbf{38.94} & \textbf{0.985}
              & \textbf{36.97} & \textbf{0.974}
              & \textbf{35.52} & \textbf{0.965}
              & \textbf{34.33} & \textbf{0.953}
              & \textbf{33.28} & \textbf{0.942}
              & \textbf{32.03} & \textbf{0.930} \\ \hline

\multirow{6}{*}{Spine-MRI}
& Cubic      & 30.18 & 0.885 & 25.87 & 0.764 & 23.65 & 0.692 & 21.85 & 0.635 & 20.45 & 0.582 & 19.32 & 0.531 & 18.25 & 0.485 \\
& TVSRN      & 32.38 & 0.925 & 26.95 & 0.812 & 24.53 & 0.735 & 23.62 & 0.701 & 22.14 & 0.645 & 21.06 & 0.602 & 19.83 & 0.548 \\
& GaussianSR & 35.25 & 0.941 & 32.13 & 0.885 & 29.32 & 0.824 & 26.25 & 0.781 & 25.10 & 0.742 & 24.12 & 0.708 & 22.84 & 0.654 \\
& MambaSR    & 36.85 & 0.955 & 32.53 & 0.918 & 30.12 & 0.871 & 28.54 & 0.842 & 27.36 & 0.809 & 26.23 & 0.778 & 24.98 & 0.732 \\
& DINet      & \underline{37.52} & \underline{0.960}
              & \underline{33.37} & \underline{0.926}
              & \underline{31.15} & \underline{0.883}
              & \underline{29.63} & \underline{0.856}
              & \underline{28.69} & \underline{0.827}
              & \underline{27.19} & \underline{0.782}
              & \underline{25.32} & \underline{0.743} \\
\cline{2-16}
& Ours       & \textbf{38.53} & \textbf{0.965}
              & \textbf{34.15} & \textbf{0.933}
              & \textbf{31.92} & \textbf{0.891}
              & \textbf{30.37} & \textbf{0.864}
              & \textbf{29.23} & \textbf{0.833}
              & \textbf{28.14} & \textbf{0.807}
              & \textbf{26.93} & \textbf{0.772} \\ \hline

\multirow{6}{*}{fastMRI}
& Cubic      & 28.50 & 0.781 & 25.40 & 0.684 & 23.25 & 0.625 & 21.60 & 0.582 & 20.17 & 0.543 & 19.20 & 0.518 & 18.23 & 0.495 \\
& TVSRN      & 30.13 & 0.801 & 27.66 & 0.716 & 24.67 & 0.655 & 23.85 & 0.616 & 22.30 & 0.581 & 21.12 & 0.556 & 19.96 & 0.534 \\
& GaussianSR & 31.27 & 0.805 & 28.48 & 0.708 & 26.35 & 0.668 & 24.35 & 0.642 & 23.23 & 0.618 & 22.05 & 0.595 & 21.05 & 0.578 \\
& MambaSR    & 32.17 & 0.812 & 30.74 & 0.751 & 28.84 & 0.728 & 27.39 & 0.712 & 26.13 & 0.689 & 25.03 & 0.672 & 23.90 & 0.654 \\
& DINet      & \underline{32.96} & \underline{0.819}
              & \underline{31.63} & \underline{0.762}
              & \underline{29.31} & \underline{0.734}
              & \underline{28.23} & \underline{0.721}
              & \underline{26.98} & \underline{0.692}
              & \underline{25.98} & \underline{0.685}
              & \underline{24.31} & \underline{0.663} \\
\cline{2-16}
& Ours       & \textbf{33.85} & \textbf{0.825}
              & \textbf{32.43} & \textbf{0.779}
              & \textbf{30.67} & \textbf{0.752}
              & \textbf{29.23} & \textbf{0.739}
              & \textbf{27.92} & \textbf{0.715}
              & \textbf{26.83} & \textbf{0.699}
              & \textbf{25.76} & \textbf{0.682} \\ \hline

\end{tabular}}
\caption{Quantitative results of arbitrary-scale MRI super-resolution on five datasets.
PSNR and SSIM are reported under scaling factors ranging from $\times2$ to $\times16$.
Bold and underlined values indicate the best and second-best performance, respectively.}
\label{tab:arbitrary}
\vspace{-0.3cm}
\end{table*}

\begin{table}
\centering
\caption{Summary of MRI datasets used for training and evaluation across
different anatomical regions.}
\label{tab:dataset_summary}
\small
\setlength{\tabcolsep}{8pt}
\begin{tabular}{c c c}
\toprule
\textbf{Dataset} & \textbf{Anatomy} & \textbf{Size} \\
\midrule
IXI & Brain & 600 subjects \\
BraTS 2024 & Brain tumor & 2200 subjects \\
Pituitary (in-house) & Pituitary gland & 300 subjects \\
Spine MRI & Spine & 218 subjects \\
fastMRI & Knee & 1600 volumes \\
\bottomrule
\end{tabular}
\vspace{-0.6cm}
\end{table}

\subsection{Experimental Details}
\paragraph{Datasets.}
We evaluate our method on diverse MRI datasets covering multiple anatomical regions, including the brain, spine, and knee.
For brain MRI, we use the IXI~\cite{jiang2018denoising} and BraTS 2024~\cite{de20242024} datasets, representing normal anatomy and pathological cases with complex structural variations.
To further assess performance on small and fine-grained structures, we include an in-house Pituitary MRI dataset collected from a collaborating hospital with real clinical scans.
For non-brain anatomy, we conduct experiments on the Spine-MRI-Dataset~\cite{van2023spider} and the fastMRI knee dataset~\cite{zbontar2018fastmri}.
A summary of dataset characteristics and statistics is provided in Table~\ref{tab:dataset_summary}.
Together, these datasets cover diverse anatomical structures and imaging conditions for arbitrary-scale MRI super-resolution. More details are in supplementary materials.
\begin{figure*}[t]
  \centering
  \includegraphics[width=\linewidth]{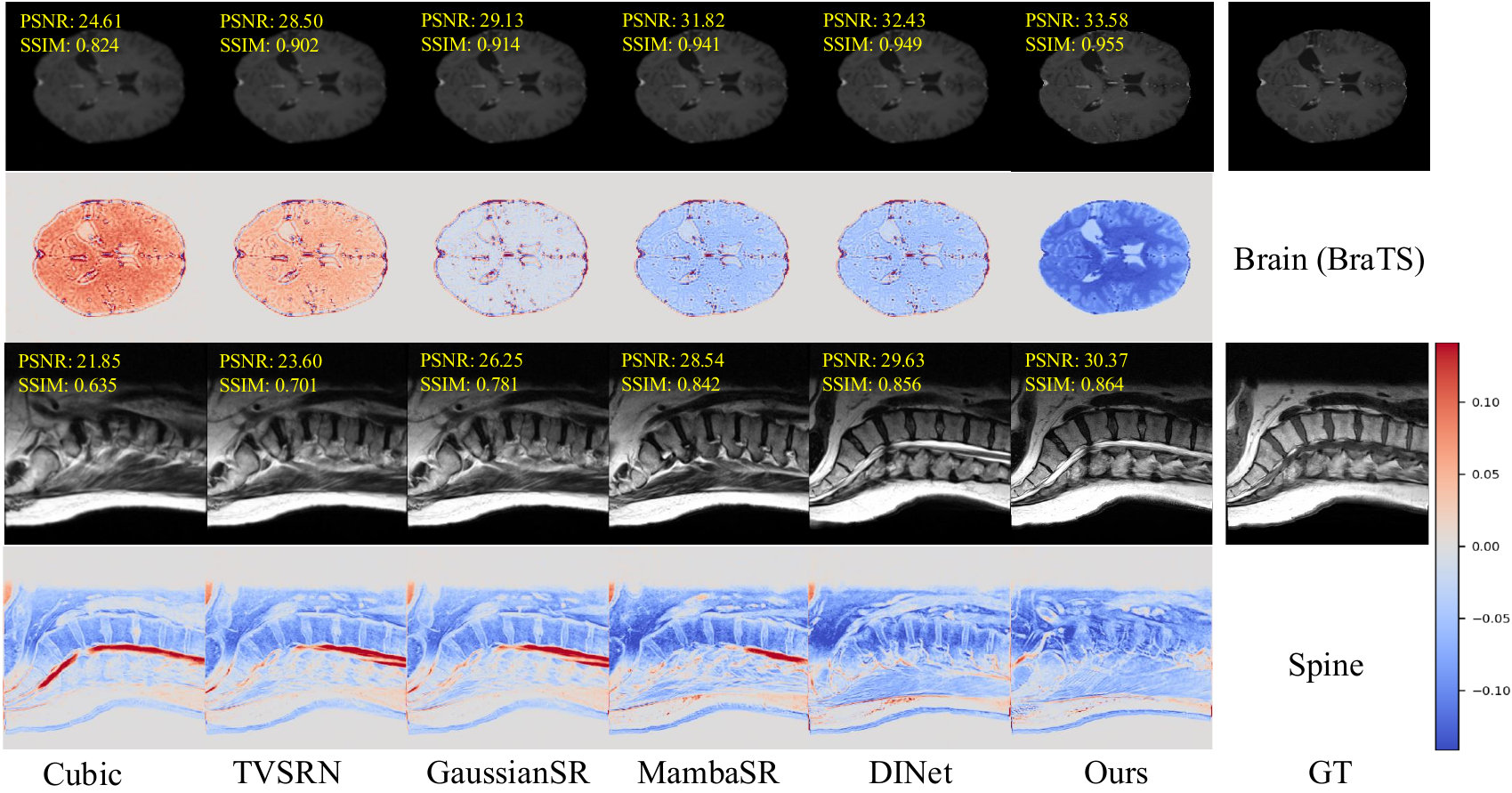} 
  \caption{Qualitative comparison of different super-resolution methods at the $\times 8$ scale. Our method produces sharper anatomical boundaries and preserves fine structural details more consistently than competing approaches.}
  \label{fig:result2}
  \vspace{-0.3cm}
\end{figure*}

\paragraph{Implementation details.}
Our PhysConSR model is implemented in PyTorch. The main experiments are conducted on a multi-GPU server equipped with four NVIDIA H100 GPUs (80GB memory per GPU). Notably, inference is lightweight and does not rely on large-scale GPU resources.


\begin{figure*}[t]
  \centering
  \includegraphics[width=\linewidth]{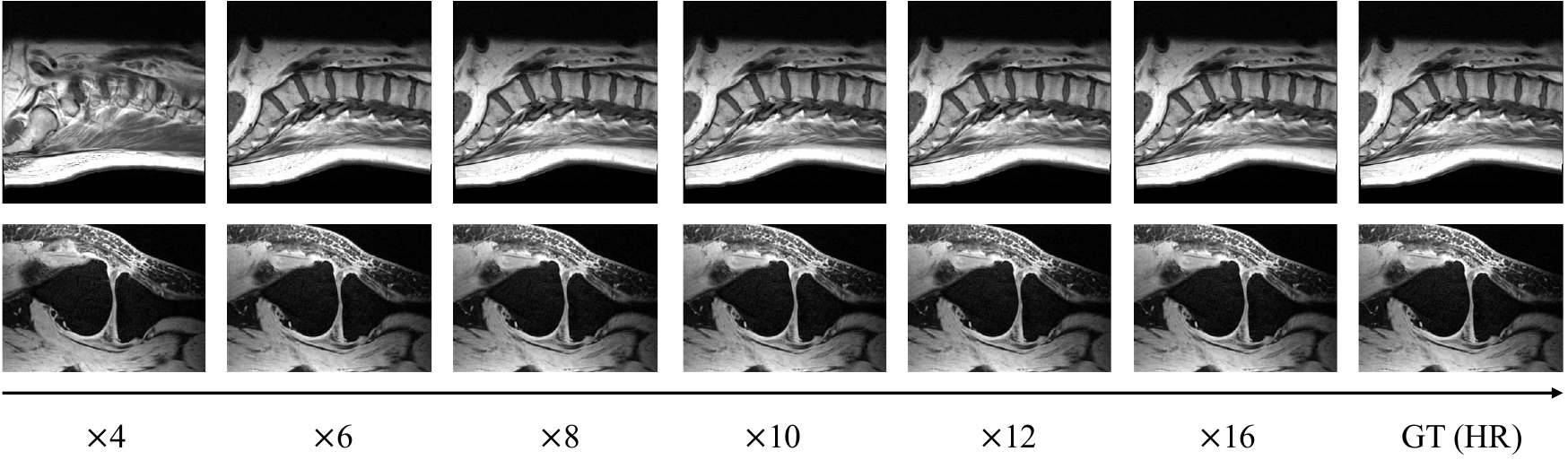} 
    \caption{Multi-scale MRI super-resolution results on spine and knee datasets from $\times4$ to $\times16$, showing consistent anatomical structures and visual quality across scales relative to the ground truths (GT).}
  \label{fig:result3}
  \vspace{-0.3cm}
\end{figure*}

\subsection{Comparisons}
We compare the proposed method with representative MRI super-resolution approaches across a wide range of upsampling factors, from low magnification to extreme scales.

The selected baselines reflect common design paradigms in MRI super-resolution. Cubic interpolation~\cite{rahim2015analysis} serves as a non-learning reference. TVSRN~\cite{yu2022rplhr} adopts convolutional feature learning for fixed-scale reconstruction. GaussianSR~\cite{hu2025gaussiansr} models images using Gaussian primitives and relies on accurate parameter estimation, which becomes increasingly challenging at high magnification. MambaSR~\cite{yan2024mambasr} leverages state-space sequence modelling. DINet~\cite{wei2025multi} employs coordinate-based implicit neural representations. Both methods improve scalability across scales but tend to degrade under extreme upsampling.

\textbf{Quantitative evaluation.}
As shown in Tab.~\ref{tab:arbitrary}, our method achieves higher PSNR and SSIM across five MRI datasets under scaling factors from $\times2$ to $\times16$. Moreover, the performance gap between different methods increases as the upsampling factor grows. At low scales ($\times2$ and $\times4$), learning-based methods clearly outperform cubic interpolation, while DINet and MambaSR achieve competitive performance across most datasets; nevertheless, our method consistently attains the best PSNR and SSIM, typically exceeding the second-best method by around 0.8–1.2 dB in PSNR. As the scale further increases, the advantage of our method becomes more pronounced across datasets, particularly under extreme magnification. For example, on the Spine-MRI dataset at $\times16$, our method achieves 26.93 dB, compared to 25.32 dB for DINet and 24.98 dB for MambaSR, and on the fastMRI dataset at $\times16$, it outperforms GaussianSR by more than 1.8 dB. Overall, the consistent improvements in both PSNR and SSIM across datasets and scales indicate that the proposed method maintains more stable reconstruction quality under large and arbitrary-scale MRI super-resolution.

\textbf{Qualitative analysis.}
To qualitatively compare different methods for MRI super-resolution, representative visual comparisons on brain (BraTS) and spine MRI at the $\times8$ scale are presented in Fig.~\ref{fig:result2}. Cubic interpolation produces over-smoothed reconstructions that blur anatomical boundaries. TVSRN partially restores structural details but struggles to recover fine anatomical patterns. GaussianSR and DINet improve overall structural continuity; however, local distortions remain evident in anatomically complex regions. MambaSR exhibits improved robustness, yet thin and elongated structures are not consistently preserved. In contrast, the proposed method yields sharper boundaries and more coherent anatomical structures. The corresponding error heatmaps show lower responses around key anatomical regions, indicating improved local reconstruction fidelity.

To examine how the proposed method behaves as the upsampling factor increases, visual results of our method on spine and knee MRI are presented in Fig.~\ref{fig:result3}. As the scale increases, the reconstruction quality remains visually stable, without noticeable structural degradation. These results indicate that the proposed approach exhibits strong robustness under large and arbitrary-scale super-resolution, particularly for anatomically complex data.

\textbf{Efficiency analysis.}
We evaluate the inference efficiency of different methods across multiple MRI datasets, with results shown in Tab.~\ref{tab:runtime}. The proposed method achieves consistently low inference latency of approximately 5--6~ms, whereas GaussianSR and MambaSR incur substantially higher computational costs, reaching hundreds or thousands of milliseconds on large-scale datasets such as fastMRI. This efficiency stems from direct continuous rendering with Gaussian primitives, which avoids progressive upsampling and scale-specific decoding. As a result, the computational cost remains nearly constant with respect to the upsampling factor, making the proposed approach well suited for practical arbitrary-scale MRI reconstruction.

\begin{table}[]
\caption{Average inference time (ms) of different super-resolution methods on
various MRI datasets.}
\begin{tabular}{c|c|c|c}
\hline
Average Time/ms & GaussianSR & MambaSR & Ours \\ \hline
IXI             & 678.5      & 132.4   & 5.8  \\ \hline
BraTS           & 926.2      & 157.2   & 5.8  \\ \hline
Pituitary       & 2846.8     & 294.2   & 5.9  \\ \hline
Spine-MRI       & 1483.2     & 193.2   & 5.8  \\ \hline
fastMRI         & 3826.4     & 332.3   & 6.1  \\ \hline
\end{tabular}
\label{tab:runtime}
\vspace{-0.6cm}
\end{table}

\subsection{Ablation Studies}
\subsubsection{Gaussian Covariance Bank Capacity}
We examine the impact of Gaussian Covariance Bank capacity on the BraTS 2024 (Brain) dataset at an upscaling factor of $\times8$. We construct covariance banks with sizes $K=\{64,128,256,512,729\}$ by selecting configurations from a fixed pool of $9^3=729$ Cholesky-parameterized candidates, while keeping all other settings unchanged.

Tab.~\ref{tab:ablation_bank_size_x8} shows that increasing $K$ consistently improves both PSNR and SSIM. Larger banks provide a richer set of anisotropic covariance priors, enabling the model to better capture the structural variability of brain MRI. Performance gains are most notable when increasing the bank size from small to moderate values, while improvements gradually saturate as $K$ approaches the full bank. The full bank ($K=729$) achieves the best overall performance.
Based on these observations, we adopt $K=729$ as the default configuration in all experiments.

\subsubsection{Effect of Adaptive Covariance Weighting}
The full model employs feature-guided adaptive weighting over the Gaussian Covariance Bank. We evaluate its effect on BraTS by replacing adaptive weighting with uniform covariance combinations.

Tab.~\ref{tab:ablation_adaptive_cov} shows that the full model consistently outperforms the uniform-weight variant across all evaluated scaling factors ($\times6$, $\times8$, $\times12$, and $\times16$) in both PSNR and SSIM. The performance gap further widens as the upsampling factor increases, suggesting that fixed covariance combinations are less effective at preserving structural fidelity under large magnification. Replacing adaptive weighting with uniform combinations reduces the model's ability to capture spatially varying anisotropy, which leads to more pronounced errors at higher scales. Overall, these results support the importance of adaptive covariance weighting for stable large-scale super-resolution.

\begin{table}[t]
\centering
\setlength{\tabcolsep}{4pt}
\caption{Ablation of covariance bank size on BraTS with $\times8$.}
\label{tab:ablation_bank_size_x8}
\begin{tabular}{c|ccccc}
\hline
$K$ & 64 & 128 & 256 & 512 & \textbf{729} \\
\hline
PSNR $\uparrow$ & 24.33 & 26.54 & 28.32 & 30.46 & \textbf{33.58} \\
SSIM $\uparrow$ & 0.912 & 0.918 & 0.933 & 0.949 & \textbf{0.955} \\
\hline
\end{tabular}
\vspace{-0.3cm}
\end{table}

\begin{table}[t]
\centering
\caption{Ablation of adaptive covariance weight on BraTS.}
\label{tab:ablation_adaptive_cov}
\begin{tabular}{c|cccc}
\hline
Scales & $\times6$ & $\times8$ & $\times12$ & $\times16$ \\
\hline
PSNR (w/o) $\uparrow$ & 34.26 & 32.46 & 30.25 & 27.46 \\
PSNR $\uparrow$        & \textbf{35.24} & \textbf{33.58} & \textbf{31.26} & \textbf{29.94} \\
\hline
SSIM (w/o) $\uparrow$ & 0.958 & 0.936 & 0.902 & 0.891 \\
SSIM $\uparrow$        & \textbf{0.966} & \textbf{0.955} & \textbf{0.929} & \textbf{0.914} \\
\hline
\end{tabular}
\vspace{-0.6cm}
\end{table}

\section{Conclusions}
We propose PhysConSR, a physics-inspired framework for arbitrary-scale MRI super-resolution based on explicit 2D Gaussian representations. By modeling MRI images in a continuous, scale-agnostic manner, PhysConSR enables efficient reconstruction at arbitrary resolutions without discrete upsampling and achieves strong performance across diverse anatomical datasets, while several limitations remain. The current framework operates on 2D slices and does not explicitly enforce volumetric consistency, and the learned Gaussian priors are derived from empirical statistics. In addition, the performance of the model under severe motion-related imaging artifacts has not been systematically evaluated. Future work will extend the framework to volumetric and multi-contrast MRI settings and improve robustness in more challenging clinical scenarios.

\bibliography{example_paper}
\bibliographystyle{icml2026}

\newpage
\appendix
The supplementary material provides additional technical details, analyses, and experimental results supporting the main paper, including dataset descriptions, preprocessing procedures, and data organization used throughout the experiments (Sec.~\ref{supp_1_data}).
We then present a detailed construction and analysis of the physics-guided Gaussian Covariance Bank, including its statistical motivation and design choices (Sec.~\ref{supp_2_gaussian_bank}).
Further visualization and qualitative analysis of the learned Gaussian priors illustrate how MRI-specific \emph{k}-space constraints are encoded in the proposed representation (Sec.~\ref{supp_3_GaussianPriors}).
Next, we analyze the properties of the continuous Gaussian representation, including its density characteristics and structural behavior across different anatomical datasets (Sec.~\ref{supp_4_gaussain_representation}).
To assess clinical relevance, we report additional subjective evaluations conducted by experienced radiologists (Sec.~\ref{supp_5_clinical}).
Finally, we include supplementary quantitative and qualitative results that further demonstrate the robustness and effectiveness of our method (Sec.~\ref{supp_6_result}).

\section{Details of the Datasets}\label{supp_1_data}
All experiments are conducted on a combination of public MRI benchmarks and a private real-world clinical dataset. To ensure consistency across datasets and experimental settings, all data are processed through a unified data preparation and supervision pipeline, which supports both paired and implicit arbitrary-scale super-resolution. Upon acceptance and subject to relevant data-sharing agreements, a subset of the private clinical dataset will be released to support further community research.
\paragraph{Data organization and loading.}
All MRI slices are organized using a unified folder-based structure, optionally accompanied by predefined split files for training and evaluation. Images are loaded as floating-point tensors with intensities normalized to $[0,1]$. Depending on dataset size and hardware configuration, data are either streamed on demand or cached to accelerate repeated access.  

\begin{figure}
  \centering
  \includegraphics[width=\linewidth]{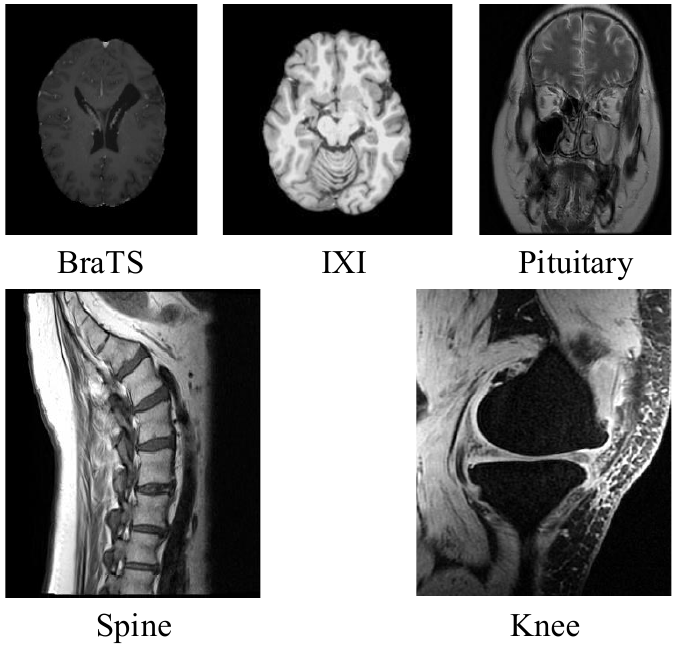} 
  \caption{Representative examples from the public MRI benchmarks and the private clinical dataset across different anatomical regions.}
  \label{fig:1_data}
  \vspace{-0.6cm}
\end{figure}

For paired super-resolution settings, low- and high-resolution images are explicitly matched to ensure spatial correspondence during training.
\paragraph{Training sample construction.}
Training samples are generated by applying task-specific dataset wrappers on top of the base image loaders. During training, random spatial crops are extracted from full-resolution images to improve sampling diversity. Basic geometric augmentations, including horizontal, vertical, and diagonal flips, are applied consistently to both inputs and targets to preserve alignment.
Low-resolution inputs are obtained either from pre-generated degraded images or by applying bicubic downsampling to high-resolution images. In downsampling-based settings, the scaling factor is randomly sampled from a predefined range, enabling arbitrary-scale training. To ensure stable optimization, a single scaling factor is shared across all samples within the same mini-batch.
\paragraph{Implicit supervision formulation.}
For implicit super-resolution training, high-resolution images are converted into coordinate-based supervision signals. Specifically, each pixel is represented by its normalized spatial coordinate and corresponding intensity value, enabling continuous modelling of image signals. Spatial coordinates are mapped to the range $[-1,1]$ according to pixel center locations to ensure consistent spatial normalization across different resolutions.
To reduce computational overhead, a fixed number of pixel samples may be randomly selected from each high-resolution target during training. This sampling strategy provides an efficient approximation of full-image supervision and is commonly adopted in implicit representation learning. For each sampled coordinate, an associated cell size is computed to represent the spatial support of the pixel in the normalized coordinate space, following standard implicit super-resolution practice.
\paragraph{Batch assembly and normalization.}
Each training sample consists of a low-resolution input image, sampled coordinates, target pixel values, corresponding cell sizes, and the scaling factor. These samples are batched and shuffled during training. Dataset-specific normalization statistics are applied prior to network input, ensuring consistent signal distributions across datasets and anatomical regions.
Representative examples from the evaluated MRI datasets are shown in Fig.~\ref{fig:1_data}.

\begin{figure*}[t]
  \vspace{-0.6mm}
  \begin{center}
    \centerline{\includegraphics[width=\textwidth]{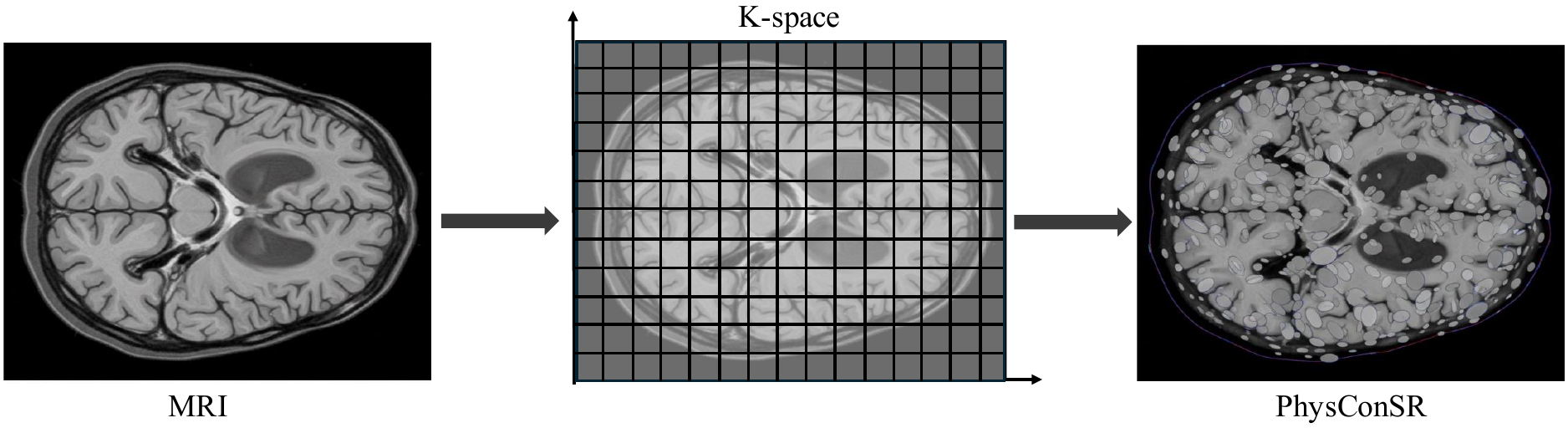}}
    \caption{Conceptual illustration of MRI image space, k-space constraints induced by acquisition, and the resulting Gaussian-based continuous representation learned by PhysConSR.}
    \label{fig:gaussian_prior_vis}
  \end{center}
  \vspace{-0.6cm}
\end{figure*}

\section{Gaussian Covariance Bank Construction}\label{supp_2_gaussian_bank}
We construct the Gaussian Covariance Bank by statistically analyzing covariance parameters obtained from 2D Gaussian Splatting (2DGS) models trained using the GaussianImage framework, as described in Algorithm~\ref{alg:gaussian_bank}.
Specifically, we apply GaussianImage-style 2DGS fitting~\cite{zhang2024gaussianimage} to high-resolution MRI slices from multiple anatomical regions.
Each trained model represents an image as a collection of 2D Gaussian primitives, whose covariance matrices $\Sigma$ are parameterized by Cholesky factors $L$ such that $\Sigma = L L^\top$.
These Cholesky factors are stored in the model checkpoints as cholesky and serve as the basis for our statistical analysis.

To characterize the empirically supported covariance space, we aggregate the Cholesky parameters from all trained 2DGS models and perform a two-pass analysis.
In the first pass, we scan all checkpoints to determine the global value range of the Cholesky parameters.
In the second pass, we accumulate per-dimension histograms to estimate the marginal distributions of each Cholesky degree of freedom.
This procedure captures the range and density of anisotropic covariance patterns naturally arising from real MRI data.

Based on the empirical distributions, we discretize the supported parameter space and construct a finite set of representative Cholesky bases, forming the Gaussian Covariance Bank
$\mathcal{B} = \{ L^{(k)} \}_{k=1}^{K}$.
During PhysConSR training, the covariance of each Gaussian kernel is expressed as a convex combination of bank elements, which injects MRI-consistent anisotropic priors derived from real data while ensuring numerical stability and interpretability.

\begin{algorithm}[t]
\caption{Gaussian Covariance Bank Construction}
\label{alg:gaussian_bank}
\KwIn{HR slices $\mathcal{D}$; checkpoint folder $\mathcal{P}$; bin width $\Delta$; bank size $K$.}
\KwOut{Gaussian Covariance Bank $\mathcal{B}=\{L^{(k)}\}_{k=1}^{K}$.}

\textbf{Fit 2D Gaussian Splatting models.}\;
\ForEach{$I \in \mathcal{D}$}{
  $\Theta \leftarrow \textsc{GaussianImageFit}(I)$;\;
  \textsc{Save}($\Theta$, $\mathcal{P}$)\;
}

\textbf{Collect Cholesky statistics.}\;
$\mathcal{M}\leftarrow$ all checkpoints in $\mathcal{P}$\;
$[g_{\min}, g_{\max}] \leftarrow$ global range of \texttt{\_cholesky} over $\mathcal{M}$\;
Initialize per-dimension histograms using bins of width $\Delta$\;
\ForEach{$p \in \mathcal{M}$}{
  $\mathbf{L}\leftarrow \textsc{Load}(p)[\texttt{\_cholesky}]$\;
  Update histograms with column-wise values of $\mathbf{L}$\;
}

\textbf{Construct covariance bank.}\;
$\mathcal{B} \leftarrow \textsc{Discretize}(\text{histograms}, K)$
\tcp*{select $K$ representative Cholesky bases}

\Return $\mathcal{B}$\;
\end{algorithm}

\begin{table*}
\centering
\caption{Subjective clinical evaluation by radiologists using a five-point scoring system. Higher scores indicate better lesion visibility and diagnostic usability. Scores are reported as mean $\pm$ standard deviation across all participating radiologists.}
\label{tab:clinical_eval}
\begin{tabular}{cccc}
\toprule
Method & Lesion Visibility $\uparrow$ & Structural Clarity $\uparrow$ & Overall Score $\uparrow$ \\
\midrule
Cubic Interpolation & 2.41 $\pm$ 0.52 & 2.68 $\pm$ 0.47 & 2.55 $\pm$ 0.49 \\
TVSRN              & 3.12 $\pm$ 0.48 & 3.25 $\pm$ 0.44 & 3.18 $\pm$ 0.46 \\
GaussianSR         & 3.47 $\pm$ 0.45 & 3.62 $\pm$ 0.41 & 3.55 $\pm$ 0.43 \\
MambaSR            & 3.71 $\pm$ 0.42 & 3.78 $\pm$ 0.39 & 3.74 $\pm$ 0.40 \\
Ours (PhysConSR)   & \textbf{4.18 $\pm$ 0.36} & \textbf{4.21 $\pm$ 0.33} & \textbf{4.20 $\pm$ 0.34} \\
\bottomrule
\end{tabular}
\vspace{-0.3cm}
\end{table*}

\section{Visualisation of Learned Gaussian Priors}\label{supp_3_GaussianPriors}
To better understand how the proposed method captures MRI-specific characteristics, we visualise the relationship between image-space anatomy, k-space constraints introduced by MRI acquisition, and the Gaussian-based representation learned by PhysConSR.

As illustrated in Fig.~\ref{fig:gaussian_prior_vis}, MRI acquisition is inherently limited by finite and often anisotropic k-space sampling. This leads to direction-dependent resolution and spatial correlations in the reconstructed images, as high-frequency components are suppressed unevenly across directions. Such effects are intrinsic to MRI and motivate the use of structured, anisotropic representations rather than isotropic image-space priors.

The right panel of Fig.~\ref{fig:gaussian_prior_vis} shows the Gaussian-based representation learned by PhysConSR. Each Gaussian primitive corresponds to a local continuous signal component, with its extent and orientation determined by the learned covariance parameters. Together, these primitives form a dense but structured decomposition that adapts to local anatomical geometry, with many Gaussians aligning with tissue boundaries and elongated structures.

We observe that the learned Gaussian covariances exhibit consistent anisotropic patterns across spatial regions. These patterns correlate with k-space sampling characteristics, suggesting that the covariance bank captures MRI-specific structure rather than arbitrary or isotropic configurations.

\section{Analysis of Gaussian Representation Density}\label{supp_4_gaussain_representation}
In this section, we analyze the density of the Gaussian-based representation learned by PhysConSR across different datasets. Specifically, we examine the number of Gaussian primitives used to represent each image and summarize the statistics at the dataset level.

\begin{figure*}
  \centering
  \includegraphics[width=0.9\linewidth]{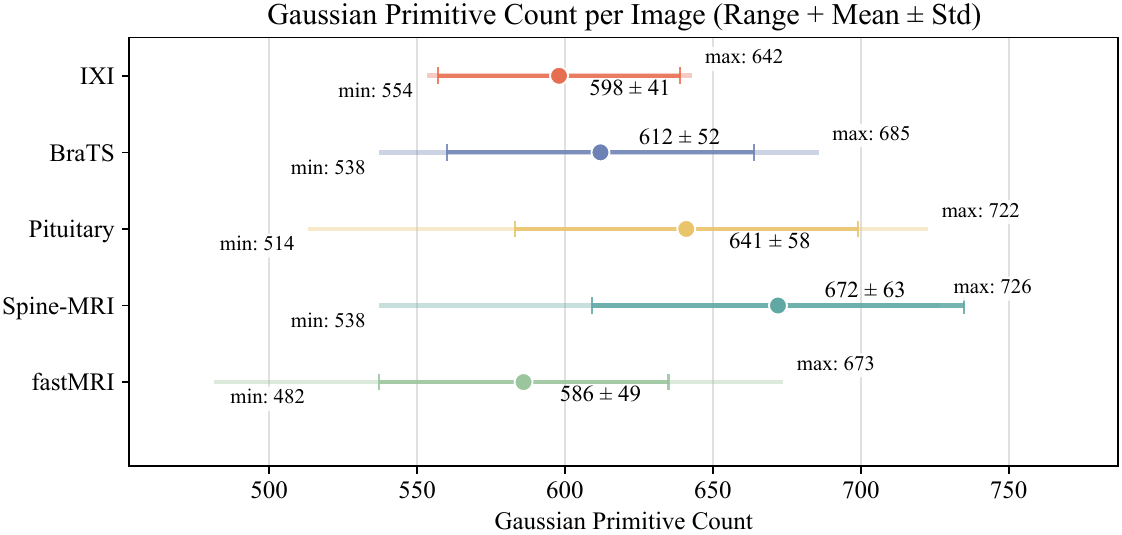} 
  \caption{\textbf{Gaussian primitive counts across datasets.} The average number of Gaussian primitives selected from the covariance bank per image, together with the corresponding standard deviation and range, is shown for each dataset.}
  \label{fig:gaussian_density}
\end{figure*}

The analysis is conducted on five datasets covering diverse anatomical structures, including IXI, BraTS, Pituitary, Spine-MRI, and fastMRI. As shown in Fig.~\ref{fig:gaussian_density}, the average number of Gaussian primitives per image ranges from approximately 586 to 672 across datasets, with standard deviations between 41 and 63. Despite differences in anatomy and imaging characteristics, the overall scale of the representation remains comparable across datasets.

Datasets with higher anatomical complexity, such as Pituitary and Spine-MRI, tend to require a larger number of Gaussian primitives per image (mean values of 641 and 672, respectively), reflecting the presence of finer structures and more heterogeneous spatial patterns. In contrast, datasets dominated by smoother or more homogeneous anatomy, such as IXI and fastMRI, are represented with fewer primitives on average (mean values of 598 and 586, respectively). These trends are consistent with the visual and structural complexity of the underlying anatomy.

Importantly, the Gaussian primitive counts do not exhibit excessive growth on anatomically complex datasets. Instead, the representation density increases moderately in response to structural complexity while remaining within a bounded range across all datasets. This behavior indicates that PhysConSR maintains a compact and stable continuous representation, adapting its capacity to anatomical variability without introducing unnecessary redundancy.

\section{Clinical Subjective Evaluation}\label{supp_5_clinical}
To assess the performance of the proposed method in real-world clinical scenarios, we conducted a subjective evaluation involving multiple experienced radiologists. The evaluation focuses on the visual quality and clinical usability of the super-resolved MRI images, with particular emphasis on the clarity, structural fidelity, and interpretability of lesion regions after super-resolution, as well as their consistency with clinically relevant anatomical context.

Each reconstructed image was independently scored using a five-point Likert scale, where higher scores indicate better perceived image quality and improved visibility of diagnostically relevant structures. The radiologists were instructed to base their judgments primarily on lesion delineation, structural sharpness, and overall diagnostic confidence, rather than purely visual sharpness or noise level. As summarized in Tab.~\ref{tab:clinical_eval}, the proposed method achieves consistently higher scores in lesion visibility, structural clarity, and overall diagnostic usability compared to competing approaches.

\section{Additional Visual Comparisons}\label{supp_6_result}
\begin{figure*}[t]
  \centering
  \includegraphics[width=\linewidth]{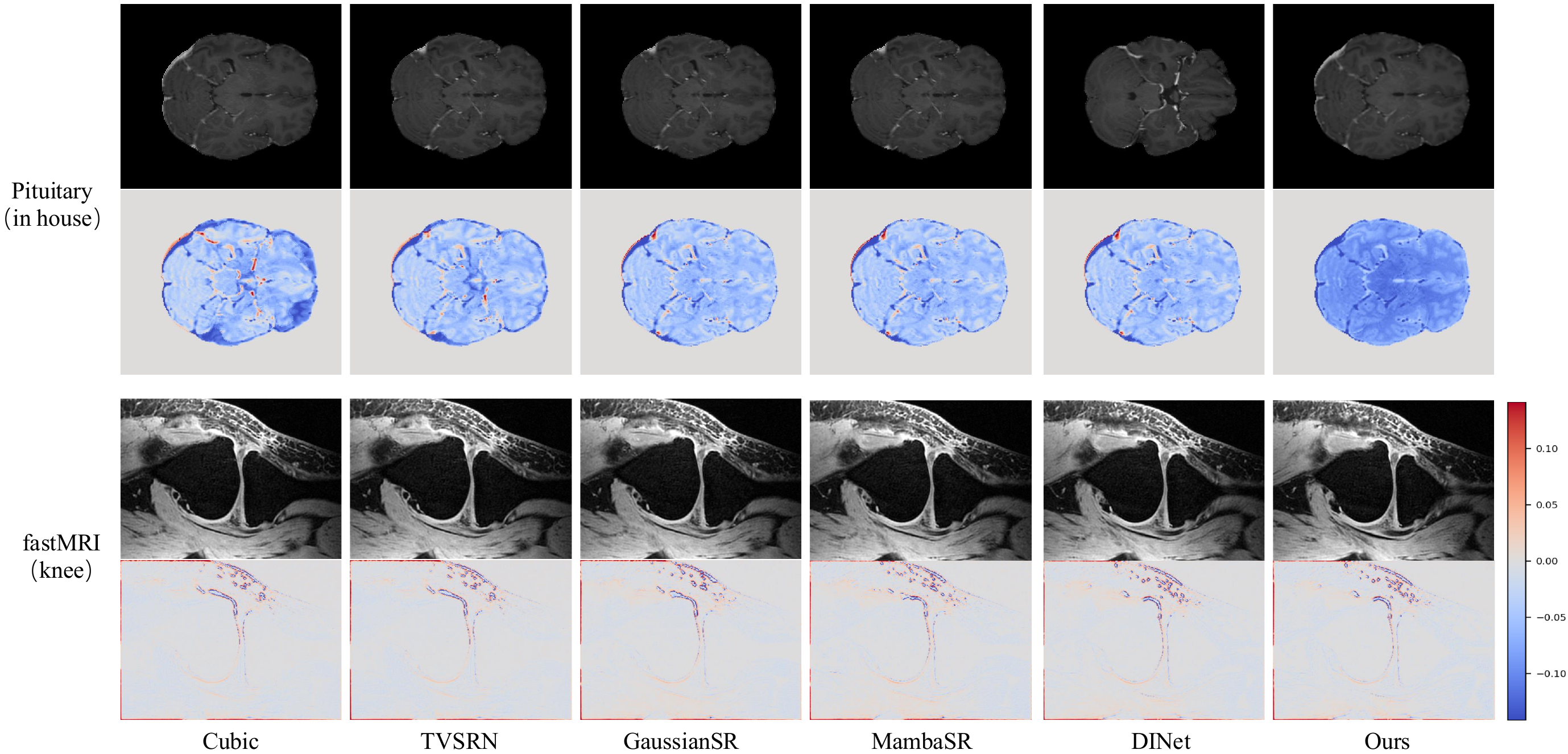} 
  \caption{Qualitative comparison on in-house Pituitary and fastMRI (knee) datasets at the $\times 8$ upsampling factor.}
  \label{fig:result_supp}
  \vspace{-0.3cm}
\end{figure*}

We provide additional qualitative comparisons to examine the behavior of PhysConSR across different anatomical regions and scaling factors. The visual results emphasize structural consistency, boundary coherence, and reconstruction stability, rather than overall visual sharpness.
Fig.~\ref{fig:result_supp} shows qualitative results on the private pituitary MRI dataset and the knee MRI dataset. Compared with competing methods, PhysConSR produces more stable and consistent super-resolution results across scales. The method preserves elongated structures and curved anatomical boundaries with higher fidelity. It maintains coherent shapes and clear boundaries even at large magnification factors.
In contrast, competing methods often introduce accumulated smoothing or local structural distortions as the scale increases. These effects lead to blurred boundaries or fragmented anatomical patterns. The differences become more evident at higher scaling factors.
Overall, these observations indicate that the proposed continuous Gaussian representation models MRI signals in a robust and scale-consistent manner. This property enables reliable arbitrary-scale super-resolution across anatomically diverse scenarios.

\end{document}